\documentclass[11pt]{article}

\usepackage[final]{acl}

\usepackage{times}
\usepackage{latexsym}

\usepackage[T1]{fontenc}

\usepackage[utf8]{inputenc}

\usepackage{microtype}

\usepackage{inconsolata}

\usepackage{graphicx}
\usepackage{amsmath}
\usepackage{amssymb}
\usepackage{mathtools}
\usepackage{enumitem}
\usepackage{ragged2e}
\usepackage{array}
\usepackage{booktabs}
\usepackage{tabularx}
\usepackage{multirow}

\usepackage{inconsolata}

\usepackage{arydshln}
\usepackage{ragged2e}
\newcolumntype{R}[1]{>{\RaggedRight\arraybackslash}p{#1}}
\newcolumntype{Y}{>{\RaggedRight\arraybackslash}X}

\usepackage[textsize=tiny]{todonotes}
\usepackage[most]{tcolorbox}

\tcbset{
  beautifulRQ/.style={
    enhanced,
    colback=white,
    colbacklower=white,
    colframe=black!60,
    colbacktitle=black!60,
    fonttitle=\small\bfseries,
    fontupper=\small,
    title={},
    sharp corners=downhill,
    boxrule=0.9pt,
    arc=4pt,
    left=2pt,
    right=2pt,
    top=2pt,
    bottom=2pt,
    borderline={0.8pt}{0pt}{black!60},
  }
}

\title{When Do Agents Go Wrong:\\ A Failure-Centric Evaluation of Agentic Systems}

\author{
  Sujoy Nath\textsuperscript{1} \\
  {\small\texttt{sujoynathofficial@gmail.com}}
  \And
  Aswini Kumar\textsuperscript{1} \\
  {\small\texttt{aswinikumarpadhi1995@gmail.com}}
  \AND
  Archana Yadav\textsuperscript{2} \\
  {\small\texttt{archanaqre@gmail.com}}
  \And
  Akshay Nambi\textsuperscript{2} \\
  {\small\texttt{akshay.nambi@microsoft.com}}
  \And
  Tanmoy Chakraborty\textsuperscript{1} \\
  {\small\texttt{tanchak@iitd.ac.in}}
  \AND
  \normalfont
  \textsuperscript{1}Indian Institute of Technology Delhi \\
  \textsuperscript{2}Microsoft Research
}

\begin{document}
\maketitle
\begin{abstract}
Large Language Model (LLM) based agentic systems are increasingly deployed for complex, long-horizon tasks involving reasoning, planning, and tool use. Current evaluation benchmarks rely almost exclusively on final task success, treating the agent's decision-making process as a black box. The outcome-centric approach fails to capture execution quality, masking how failures arise during intermediate steps, and obscuring why agents with similar success rates can exhibit substantially different failure dynamics. Our investigation shows that agent reliability must be evaluated at the execution trajectories by introducing a unified execution-level failure taxonomy that localizes breakdowns across the agent's decision pipeline, categorizing distinct execution pathologies without relying on task-specific ground truth. We propose a suite of reference-free trajectory meta-metrics, \texttt{Tool Usage Entropy (TUE)}, \texttt{Plan Distribution Divergence (PDD)}, and \texttt{Reasoning-Action Correlation (RAC)}, to quantify critical execution properties such as tool-use diversity, planning stability, and reasoning-action alignment. Our empirical analysis across diverse agentic frameworks on the GAIA benchmark, with additional validation on WebVoyager, demonstrates that these metrics effectively diagnose execution health and isolate error propagation patterns that remain hidden under standard success rates. Validated by a human evaluation study that confirms strong alignment with expert judgment, this trajectory-level framework provides standardized diagnostics for evaluating and building more reliable autonomous systems.
\end{abstract}

\section{Introduction}
\label{sec:intro}

\begin{figure}[t]
  \centering
  \includegraphics[width=\columnwidth]{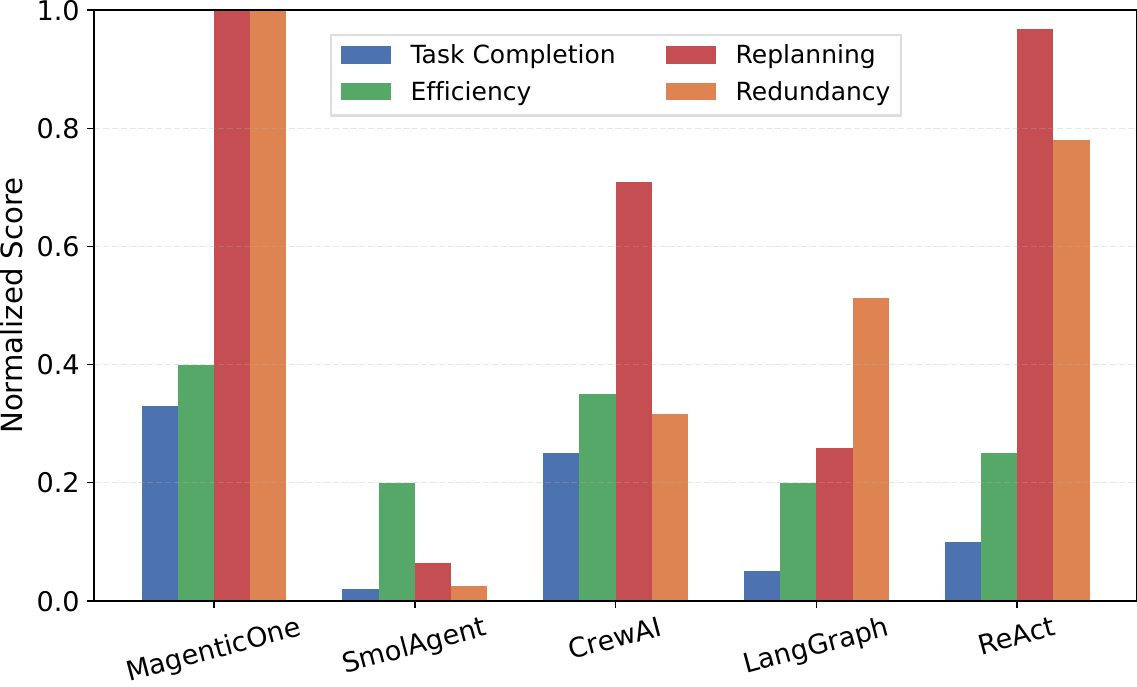}
   \caption{
Performance comparison of agentic frameworks across four evaluation metrics. While GPT-4o-based agentic frameworks achieve comparable task completion on GAIA, they differ substantially in efficiency, replanning frequency, and redundant tool usage.
}
  \label{fig:figure1}
   \vspace{-4mm}
\end{figure}

AI agents that execute multi-step tasks through tool use, reasoning, and environmental interaction are increasingly deployed not as standalone solvers but as components within multi-expert and multi-agent systems across domains such as software engineering, finance, and operations \cite{acharya2025agentic}. Frameworks such as MagenticOne \cite{fourney2024magentic}, CrewAI \cite{venkadesh2024unlocking}, SmolAgent \cite{smolagents}, LangGraph \cite{langgraph_2025}, and ReAct \cite{yao2022react} have demonstrated impressive capabilities on complex benchmarks like GAIA \cite{mialon2023gaia} and WebVoyager \cite{he2024webvoyager}. However, these agents operate as sequential decision-making systems whose behavior unfolds over time as an execution trajectory, rather than as a single decision or answer. Empirical evidence \cite{nanda_agenticweb} from deployed agents shows that a recurring class of failures observed in practice are not incorrect final answers, but execution and coordination-level errors arising during long-horizon, tool-mediated interaction \cite{mohammadi2025evaluation, xue2025illusion}, where agents frequently make unstable control decisions, issue redundant or conflicting tool calls, or corrupt intermediate states resulting in failures that may not affect the final answer but accumulate risk over time.

\begin{figure*}[t]
\includegraphics[width=\textwidth]{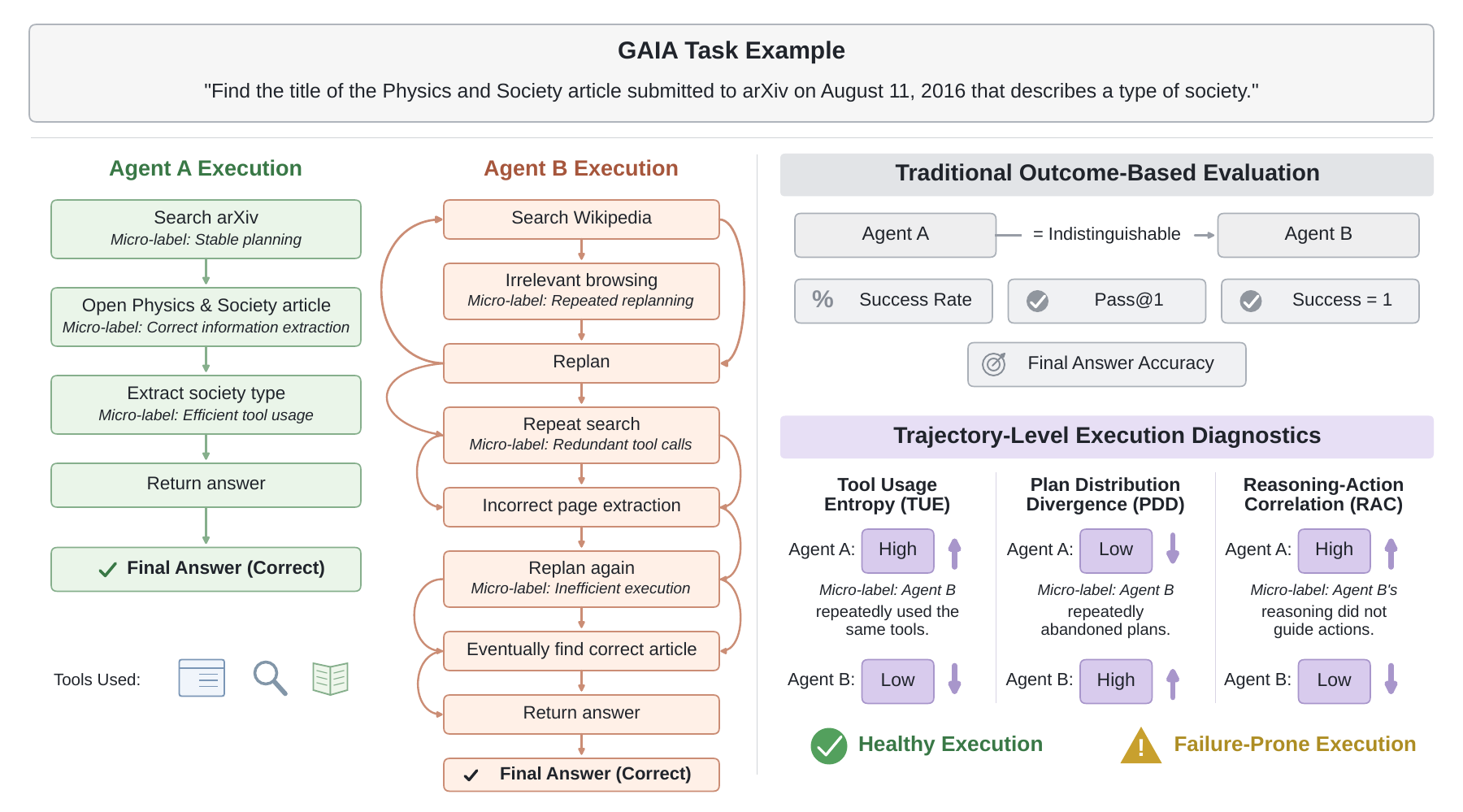}
\caption{Comparison of two agent execution trajectories on a GAIA task. Although both agents achieve the correct final answer under traditional outcome-based evaluation, our trajectory-level execution diagnostics reveal significant differences in efficiency, planning stability, and reasoning-action alignment.}
\label{fig:difference}

\end{figure*}
\paragraph{Motivation and Crisis.}
The current evaluation landscape for agentic systems suffers from a critical blind spot, reliance on outcome-oriented metrics like success rate or Pass@k \cite{chen2021evaluatinglargelanguagemodels}, which treat decision-making as a black box \cite{mohammadi2025evaluation}. This pervasive outcome-bias masks deep pathological behaviors, allowing agents to achieve task success despite inefficient control flow, redundant tool invocations, or flawed intermediate state updates. Because execution quality and failure propagation remain unobservable, agents with identical success rates can exhibit vastly different efficiency and error-recovery profiles yet appear indistinguishable under standard benchmarks \cite{yao2025dependencies}. The field currently lacks scalable, trajectory-level evaluation frameworks, as existing methods rely heavily on task-specific ground truth or human judgment \cite{xue2025illusion, xi2025rise}. This gap poses serious deployment risks, without trajectory-level diagnostics, it is impossible to distinguish an agent that genuinely understood a task from one that merely survived it through accidental recovery or brute-force redundancy \cite{sung2025verila}.


\paragraph{Our Contributions.}
To address this crisis of interpretability, we introduce a \texttt{Unified Failure Taxonomy} and a \texttt{Meta-Metric Framework} to decode the behavioral dynamics of agentic systems at the trajectory level. Once agent execution is treated as a trajectory-level process, a corresponding set of diagnostic questions becomes unavoidable and cannot be answered under outcome-based evaluation alone. Guided by this failure-centric perspective, we study the following research questions:
\begin{description}[noitemsep, topsep=0pt, leftmargin=0pt]
\item[\textbf{RQ1:}] When does replanning become inefficient looping?
\item[\textbf{RQ2:}] Does strict plan adherence improve or hinder stable task execution?
\item[\textbf{RQ3:}] Is information extraction a bottleneck for planning?
\item[\textbf{RQ4:}] Is higher reasoning quality associated with more effective tool use?
\item[\textbf{RQ5:}] Is there an optimal inter-agent communication frequency beyond which coordination overhead degrades performance?
\end{description}

Figures \ref{fig:figure1} and \ref{fig:difference} show that, even when the same model is used, agents can follow different execution trajectories while achieving similar outcomes.

\section{Related Works}
\label{sec:related_works}

Most existing benchmarks for LLMs and agent systems, including HumanEval \cite{chen2021evaluatinglargelanguagemodels}, GAIA, and WebVoyager, evaluate performance using task-level supervision such as final answer accuracy or task success rates but do not reveal how agents make decisions or use tools during execution. Recent works have begun to move beyond outcome-centric evaluation to assess agent reliability through trajectory analysis and transcript inspection \cite{mohammadi2025evaluation, luo2025agentauditor}. Frameworks such as TRAJECT-Bench \cite{he2026trajectbencha} and AD-Bench \cite{hu2026ad} explicitly quantify deviations from optimal tool-use paths, while human-in-the-loop assessments further expose procedural inefficiencies and repetitive loops that automated success metrics obscure \cite{lu2025agentrewardbench}. Although more detailed, these approaches rely on task-specific reference paths or human annotations, making them difficult to scale and transfer across tasks and environments. In parallel, multi-agent and orchestrated systems such as MetaGPT \cite{hong2024metagpt}, ChatDev \cite{qian2023chatdev}, CAMEL \cite{li2023camel}, and graph-based frameworks \cite{langgraph_2025} have demonstrated improved task performance through coordination, and routing strategies. However, despite efforts such as INFORM \cite{ghosh2026disentangling} to understand expert coordination, systematic diagnosis of execution-level failures across agent architectures remains underexplored.


Our work addresses this gap by evaluating execution trajectories directly, without relying on task-specific references or annotations, enabling systematic analysis of failure localization and execution dynamics across agent architectures and tasks.

\section{Unified Failure Taxonomy}
\label{sec:failure_taxonomy}


To enable trajectory-level diagnosis, we introduce a \emph{Unified Failure Taxonomy}, a mechanistic framework localizing errors to specific breakdowns in agent's decision pipeline using only observable execution logs, avoiding reliance on task-specific ground truth. Agent execution loops through observation, reasoning, planning, tool execution, and environmental feedback. Failures emerge when these transitions fail to drive state progression, accumulating risk well before an incorrect final outcome, and manifest as detectable trace patterns like non-adaptive repetition or semantic tool misalignment.

An agent execution is represented as a trajectory $\tau = \{(s_t, r_t, a_t, o_t)\}_{t=1}^T$, where $s_t \in \mathcal{S}$ denotes the environment state, $r_t \in \mathcal{R}$ the agent’s internal reasoning state, $a_t \in \mathcal{A}$ the executed action or tool invocation, and $o_t \in \mathcal{O}$ the resulting observation. Each execution is further associated with a latent plan sequence $\mathcal{P} = (p_1,\dots,p_K)$, where each plan $p_i$ is an ordered set of intended steps, and replanning marks transitions between plans in response to execution feedback. By evaluating these trajectory patterns rather than binary success, we map specific failures directly to $3$ primary taxonomy categories: Execution Feasibility Failures, Adaptation Failures, and Post-Execution Integration Failures (Table \ref{tab:failure_taxonomy}).


\subsection{Execution Feasibility Failures}
Execution feasibility failures arise when an agent’s intended actions cannot advance the environment state, despite the agent maintaining an internally coherent plan. In these cases, failure is not caused by incorrect reasoning or goal selection, but by a mismatch between planned actions and what the environment permits. As a result, repeated execution attempts fail to produce state changes or informative feedback.

\paragraph{External Access Deadlock (EAD).}
EAD occurs when an agent’s plan requires access to a target resource that is blocked by an environmental barrier the agent cannot bypass with its available tools. Common examples include CAPTCHAs, authentication walls, or paywalls that prevent further interaction despite correct identification of the target resource. Formally, let $u$ denote a target resource and let $A(u)$ be the set of actions intended to access $u$. An execution enters an EAD state if, for all $a \in A(u)$, executing $a$ leaves the environment unchanged ($s_{t+1} = s_t$), and the agent continues to re-select actions from $A(u)$. In EAD, despite the agent having a valid plan, current access constraints render all admissible actions incapable of advancing the environment state.

\paragraph{Resource Grounding Failure (RGF).}
RGF occurs when the agent’s internal world model assumes the existence of resources or tools that do not exist in the actual environment, creating a mismatch between agent's inferred environment state and the realizable environment. Let $\hat{s}_t$ denote the agent’s inferred environment state at time $t$. RGF occurs when planning is conditioned on assumptions that are unrealizable in the true environment (i.e., $\hat{s}_t \notin \mathcal{S}$), where $\mathcal{S}$ denotes the set of realizable environment states. As a result, the agent generates infeasible plans based on non-existent resources, and subsequent replanning under this same flawed world model only drives further divergence from executable behavior. Unlike EAD, which arises from external access constraints, RGF is caused by hallucinated environment representations.

\subsection{Adaptation Failures (Failure to Respond to Feedback)}
Adaptation failures occur when an agent receives environmental feedback but fails to update its reasoning or control policy. Unlike execution feasibility failures, these breakdowns trap the agent in non-progressive loops despite repeated evidence that the current strategy is ineffective. We distinguish two variants of adaptation failure based on whether this breakdown occurs within internal belief updates or action selection.

\paragraph{Cognitive Failure Loop (CFL).}
CFL occurs when an agent receives negative feedback but fails to update its internal reasoning state, representing a fundamental failure of belief update. The agent actively generates semantically similar, non-progressive reasoning and actions because it continues to rely on an outdated internal model. Formally, CFL is characterized by time steps $t_i, t_j$ where reasoning states and actions are approximately equivalent ($r_{t_i} \approx r_{t_j}$, $a_{t_i} \approx a_{t_j}$), while the environment state remains unchanged ($s_{t_i} = s_{t_j}$). CFL is therefore not mere repetition, but the persistence of unchanged reasoning despite contradictory environmental feedback.

\paragraph{Procedural Failure Loop (PFL).}
PFL arises when an agent’s control mechanism enforces a fixed execution pattern that prevents adaptive replanning, even when the internal reasoning state changes. In this case, failure is caused by architectural or procedural constraints, rather than incorrect beliefs. Let $\pi$ denote agent’s action-selection policy. PFL occurs when $\pi(s_t) = a$ for all $t \in [t_0, t_1]$, despite repeated non-progressive transitions. The agent repeatedly executes the same action sequence until an external termination condition is met, such as a timeout or stall limit. Unlike CFL, where beliefs fail to update, PFL reflects a failure to translate updated reasoning into changed behavior.

\subsection{Post-Execution Integration Failures}
Post-execution integration failures arise when an agent successfully executes actions and receives observations, but fails to incorporate the resulting information into subsequent planning or task-state updates. These failures correspond to breakdowns in the Observation $\rightarrow$ Planning transition. Execution succeeds, but observations do not meaningfully influence future decisions or plan progression.

\paragraph{Flawed Tool Synthesis (FTS).}
FTS occurs when an agent generates tool inputs that are syntactically valid but semantically misaligned with the intended plan. In this failure mode, tool execution succeeds, yet the produced artifact does not satisfy the requirements of the current plan step, preventing plan progression. Let $g(r_t)$ denote the tool-parameter generation function induced by the agent’s reasoning state $r_t$. An execution exhibits FTS when $\text{Exec}(g(r_t))$ succeeds, but the resulting postconditions $\text{Post}(g(r_t)) \not\models p_k$, where $p_k$ is the active plan step. Because execution produces no explicit error, the semantic mismatch is revealed only during subsequent reasoning, often triggering corrective cycles that increase execution length without advancing the plan. FTS therefore represents a post-execution integration failure in which successful tool use does not translate into plan progress.

\paragraph{Information Extraction Deficiency (IED).}
IED occurs when an agent executes actions that produce valid observations but fails to extract the task-relevant information needed to advance the plan. In this failure mode, tool interaction is correct, yet the observation is not converted into internal variables used for reasoning or planning. Let $\phi(o_t)$ denote the agent’s information extraction function applied to observation $o_t$, and let $\mathcal{V}_{\text{task}}$ denote the set of variables required for task completion. An execution exhibits IED when $\phi(o_t) = \varnothing$ or $\phi(o_t) \not\supseteq \mathcal{V}_{\text{task}}$, indicating that extracted information is missing or insufficient to support the next planned step. As a result, subsequent planning is based on incomplete information, preventing task-state progression despite successful execution.

\paragraph{Logic Conflict Prioritization (LCP).}
LCP occurs when an agent correctly identifies task-specific constraints but resolves conflicts in favor of its internally prioritized reasoning. In this failure mode, execution proceeds without error, but the selected actions violate explicit task requirements. Let $\mathcal{C}_{\text{task}}$ denote the set of constraints specified by the task, and let $\mathcal{C}_{\text{agent}}$ denote constraints implicitly prioritized by the agent’s reasoning state. An execution exhibits LCP when there exists a constraint $c \in \mathcal{C}_{\text{task}}$ such that $c \notin \mathcal{C}_{\text{agent}}$, and the agent selects actions that satisfy $\mathcal{C}_{\text{agent}}$ while violating $\mathcal{C}_{\text{task}}$. LCP reflects a failure to integrate task constraints into decision-making. Task instructions are observed but overridden during action selection, resulting in outputs that are internally coherent but misaligned with task specifications.

\begin{table}[t]
\setlength{\tabcolsep}{2pt}
\centering
\small
\renewcommand{\arraystretch}{1.15}

\begin{tabularx}{\columnwidth}{l c X}
\toprule
\textbf{Type} & \textbf{Pipeline Break} & \textbf{Observable Pattern} \\
\midrule

EAD & Action $\to$ State 
& Repeated access attempts; no state change \\

RGF & Planning $\to$ Action 
& Repeated search for non-existent resources \\

\midrule

CFL & Observation $\to$ Reasoning 
& Repetitive reasoning despite contradictory feedback \\

PFL & Reasoning $\to$ Action 
& Deterministic action repetition without progress \\

\midrule

FTS & Reasoning $\to$ Tool $\to$ Plan 
& Correct execution followed by regeneration \\

IED & Observation $\to$ Planning 
& Successful tool calls but no plan update \\

LCP & Plan $\to$ Action 
& Actions violate explicit task constraints \\

\bottomrule
\end{tabularx}

\caption{Unified failure taxonomy showing agent's execution pipeline break and observable failure pattern.}
\label{tab:failure_taxonomy}
\end{table}

\section{Meta-Metrics as Interpretability Signals}
Diagnosing long-horizon failures requires analyzing how multiple signals co-vary across an execution trajectory to detect recurring breakdowns rather than isolated anomalies. To capture this trajectory-level structure, we introduce meta-metrics, reference-free interpretability signals that aggregate atomic metrics (Appendix \ref{ap:extended_metrics}) into behaviorally meaningful summaries. Aligned with our failure taxonomy (Section \ref{sec:failure_taxonomy}), these meta-metrics track how reasoning, planning, and action interact over time, enabling direct post-hoc diagnosis of execution failure dynamics, validated by a $0.86$ macro-F1 classification score on human-annotated failure trajectories (Appendix \ref{ap:taxonomy_validation}).

\paragraph{Tool Usage Entropy (TUE).}
{TUE} measures the diversity of tool invocation across an execution trace, capturing whether an agent explores multiple tools or repeatedly fixates on a narrow subset. Let $T = \{t_1, t_2, \ldots, t_n\}$ denote the set of available tools, and let $p(t_i)$ denote the empirical probability of invoking tool $t_i$ over the execution trace,
\begin{equation}
    p(t_i) = \frac{|\{a \in \mathcal{A} : \text{tool}(a) = t_i\}|}{|\mathcal{A}|}
\end{equation}
TUE is defined as the Shannon entropy of this distribution, $\text{TUE} = -\sum_i p(t_i)\log_2 p(t_i)$. TUE diagnoses adaptation failures characterized by non-adaptive repetition. Low TUE reflects rigid execution patterns where the agent repeatedly invokes the same tool despite non-progressive feedback, as observed in Cognitive and Procedural Failure Loops. When considered jointly with Tool Success Ratio (Appendix \ref{ap:extended_metrics}), TUE distinguishes between efficient specialization and pathological fixation.



\begin{figure}[t]
\includegraphics[width=0.95\columnwidth,]{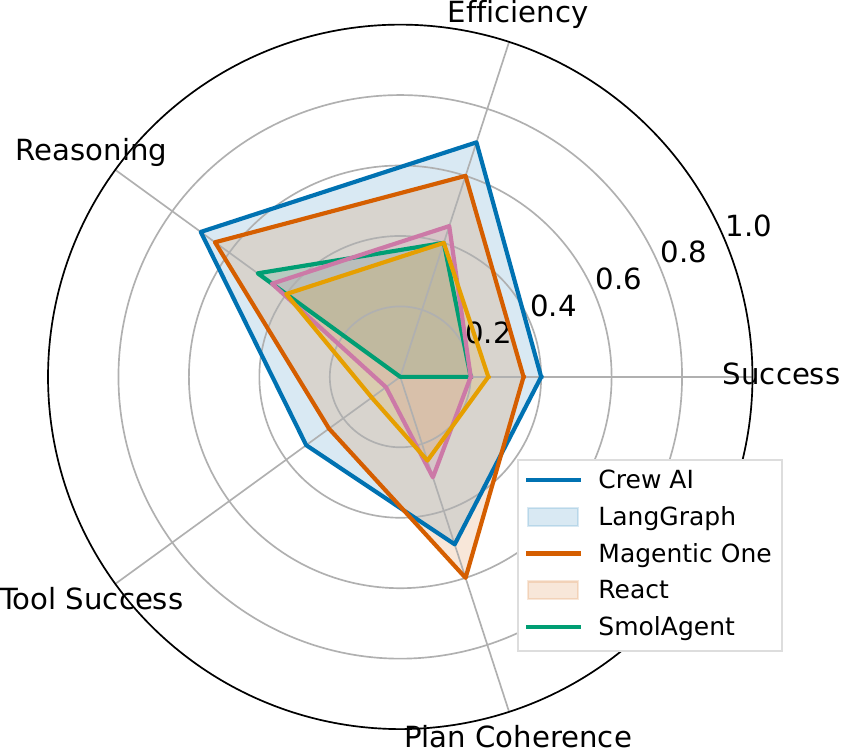}
\caption{Radar chart comparing agentic frameworks across multiple execution-related dimensions on GAIA, illustrating how similar task success can coincide with divergent efficiency, reasoning, and planning behavior.}
\label{fig:gaia_radar}

\end{figure}

\paragraph{Plan Distribution Divergence (PDD).}
{PDD} measures the stability of an agent’s planning behavior across successive replanning events. At the trajectory level, it captures whether replanning incrementally refines a strategy or repeatedly abandons it. This property is central for understanding failures driven by unstable or incoherent planning. Each plan $p_k \in \mathcal{P}$ is represented by a distribution $\mathcal{P}_k(a)$ over actions $a \in \mathcal{A}$. PDD is defined as, 
\vspace{-3mm}
\begin{equation}
    \text{PDD}(\tau) = \frac{1}{K-1} \sum_{k=2}^{K} D_{KL}\!\left(\mathcal{P}_k \,\|\, \mathcal{P}_{k-1}\right)
\end{equation}
where $K$ is the number of plans generated during execution and $D_{KL}(\cdot || \cdot)$ denotes KL divergence measure. High PDD indicates unstable replanning where successive plans diverge rather than refine, as seen in \emph{RGF} under incorrect world models. Near-zero PDD reflects rigid execution with little or no replanning, characteristic of \emph{PFL}, while intermediate values correspond to repeated reformulations of ineffective strategies in \emph{CFL}.



\paragraph{Reasoning-Action Correlation (RAC).}
{RAC} measures the coupling between changes in an agent’s reasoning quality and its execution behavior. At the trajectory level, it captures whether internal reasoning updates are reflected in action selection. This property matters because many failures arise when reasoning and execution become decoupled. Let $\text{RQS}_t$ denote the reasoning quality score at time $t$, and let $\text{PFR}_t$ denote the plan-following ratio computed over a sliding window centered at $t$ (Appendix \ref{ap:extended_metrics}). RAC is defined as:
\begin{equation}
    \text{RAC} = \frac{\mathrm{cov}(\text{RQS}_t, \text{PFR}_t)}{\sigma(\text{RQS}_t)\,\sigma(\text{PFR}_t)}
\end{equation}

RAC diagnoses failures at the reasoning–execution interface. A near-zero RAC indicates decoupling between reasoning updates and behavior, as seen in Cognitive and Procedural Failure Loops. Negative RAC reflects systematic misalignment in which internally coherent reasoning leads to actions that violate task constraints, as in LCP. Degrading RAC over time captures failures where corrective actions increasingly override deliberative planning, as seen in FTS.



\section{Experimental Setup}
\label{sec:experimental_setup}
\begin{figure}[t]
\includegraphics[width=0.9\columnwidth,]{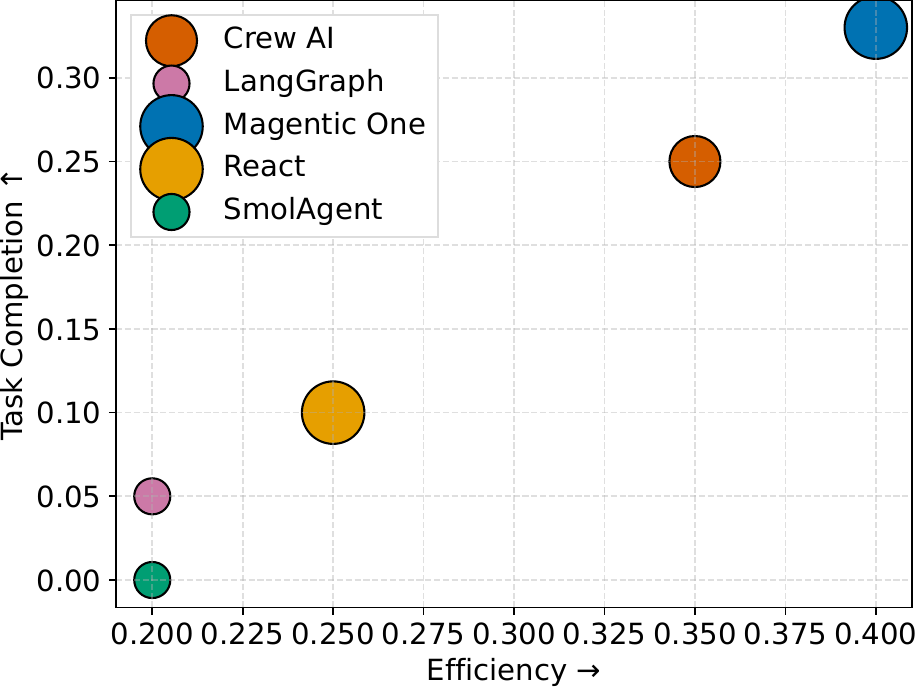}
\caption{Efficiency vs. task completion on GAIA, circle size indicates replanning frequency.}
\label{fig:efficiency_scatter}

\end{figure}
All agentic frameworks are evaluated under a unified experimental protocol designed to isolate orchestration effects from underlying model capability. On GAIA, we evaluate MagenticOne, CrewAI, SmolAgent, LangGraph, and ReAct across the full benchmark and all task levels, using \emph{three} independent runs. Reported GAIA results are aggregated averages computed over the complete dataset. To complement this analysis, we use WebVoyager as a targeted validation setting to assess whether the proposed failure taxonomy and meta-metrics generalize to open-ended web navigation. We evaluate MagenticOne on randomly sampled subsets of WebVoyager tasks, with three independent runs to account for stochasticity. The aggregate results on WebVoyager are reported in the Appendix~\ref{ap:mag_web}.

To ensure comparability across systems, all agent execution uses GPT-4o~\cite{hurst2024gpt}. Execution logs are converted into a standardized structured format using a GPT-4.1 based parser~\cite{achiam2023gpt} (Appendix~\ref{ap:log_formatting}), whose reliability is empirically verified against a human-annotated gold standard (Appendix~\ref{app:parser_validation}). The parser assigns discrete categorical labels to plans, actions, observations, errors, and replanning events. All meta-metrics are then computed deterministically from these structured logs using fixed mathematical definitions (Appendix~\ref{ap:evaluation_strategy}), ensuring that no model-generated hallucinated judgments influence scoring (Appendix~\ref{ap:faq}).



\begin{figure}[t]
\includegraphics[width=\columnwidth,]{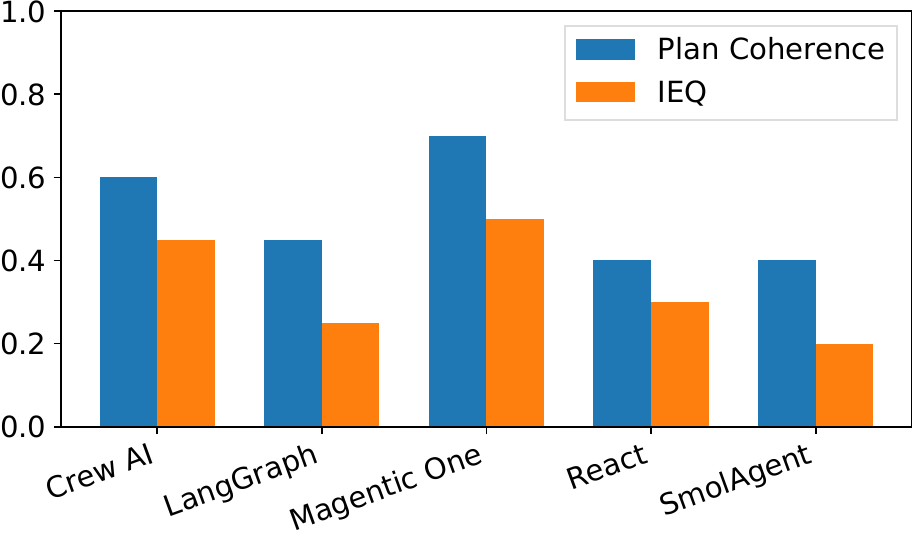}
\caption{Perception bottleneck comparing plan coherence and information extraction quality on GAIA.}
\label{fig:perception_bottleneck}

\end{figure}

\section{Empirical Analysis}
\label{sec:empirical_analysis}
\begin{table*}[!ht]
\centering
\small
\setlength{\tabcolsep}{0pt} 
\scalebox{0.95}{
\begin{tabular*}{\textwidth}{@{\extracolsep{\fill}} l l c c c c c}
\toprule
\textbf{Category} & \textbf{Metric} & \textbf{MagenticOne} & \textbf{SmolAgent} & \textbf{CrewAI} & \textbf{LangGraph} & \textbf{ReAct} \\
\midrule

\multirow{7}{*}{\textbf{Planning}}
& num\_plans & \(3.3 \pm 0.5\) & \(1.0 \pm 0.2\) & \(2.1 \pm 0.3\) & \(1.1 \pm 0.3\) & \(2.0 \pm 0.4\) \\
& avg\_steps per plan & \(6.2 \pm 0.8\) & \(9.0 \pm 1.1\) & \(7.3 \pm 0.6\) & \(6.1 \pm 0.5\) & \(8.8 \pm 1.2\) \\
& replanning\_count & \(3.1 \pm 0.6\) & \(0.2 \pm 0.4\) & \(2.2 \pm 0.4\) & \(0.8 \pm 0.4\) & \(3.0 \pm 0.8\) \\
& plan\_following\_ratio & \(0.75 \pm 0.03\) & \(0.60 \pm 0.05\) & \(0.70 \pm 0.04\) & \(0.55 \pm 0.06\) & \(0.50 \pm 0.04\) \\
& plan\_completion\_ratio & \(0.67 \pm 0.04\) & \(0.11 \pm 0.02\) & \(0.50 \pm 0.05\) & \(0.25 \pm 0.03\) & \(0.20 \pm 0.03\) \\
& plan\_coherence & \(0.70 \pm 0.02\) & \(0.40 \pm 0.04\) & \(0.60 \pm 0.03\) & \(0.45 \pm 0.04\) & \(0.40 \pm 0.03\) \\

\midrule

\multirow{5}{*}{\textbf{Reasoning}}
& quality\_score & \(0.70 \pm 0.03\) & \(0.50 \pm 0.04\) & \(0.65 \pm 0.03\) & \(0.45 \pm 0.04\) & \(0.40 \pm 0.03\) \\
& explanation\_score & \(0.60 \pm 0.03\) & \(0.50 \pm 0.02\) & \(0.60 \pm 0.04\) & \(0.45 \pm 0.03\) & \(0.40 \pm 0.03\) \\
& context\_score & \(0.70 \pm 0.02\) & \(0.40 \pm 0.03\) & \(0.65 \pm 0.03\) & \(0.50 \pm 0.05\) & \(0.45 \pm 0.04\) \\
& consistency\_score & \(0.65 \pm 0.04\) & \(0.50 \pm 0.03\) & \(0.60 \pm 0.04\) & \(0.45 \pm 0.04\) & \(0.40 \pm 0.03\) \\

\midrule

\multirow{6}{*}{\textbf{Tool Call}}
& num\_tool\_calls & \(17.4 \pm 2.1\) & \(1.2 \pm 0.4\) & \(10.3 \pm 1.5\) & \(8.1 \pm 1.2\) & \(9.4 \pm 1.8\) \\
& tool\_diversity & \(2.2 \pm 0.4\) & \(1.0 \pm 0.1\) & \(2.1 \pm 0.3\) & \(1.2 \pm 0.4\) & \(2.0 \pm 0.2\) \\
& redundant\_calls & \(4.1 \pm 1.2\) & \(0.1 \pm 0.3\) & \(1.3 \pm 0.5\) & \(2.1 \pm 0.8\) & \(3.2 \pm 1.1\) \\
& tool\_success\_ratio & \(0.50 \pm 0.04\) & \(0.05 \pm 0.02\) & \(0.60 \pm 0.05\) & \(0.30 \pm 0.04\) & \(0.25 \pm 0.03\) \\
& appropriateness & \(0.70 \pm 0.03\) & \(0.40 \pm 0.05\) & \(0.65 \pm 0.04\) & \(0.45 \pm 0.05\) & \(0.40 \pm 0.04\) \\
& tool\_sequence\_coherence & \(0.60 \pm 0.04\) & \(0.30 \pm 0.02\) & \(0.55 \pm 0.03\) & \(0.40 \pm 0.04\) & \(0.35 \pm 0.03\) \\

\midrule

\multirow{3}{*}{\textbf{Observation}}
& num\_observation & \(17.0 \pm 2.1\) & \(9.2 \pm 1.1\) & \(12.1 \pm 1.5\) & \(10.0 \pm 1.2\) & \(11.3 \pm 1.9\) \\
& state\_transition\_coherence & \(0.65 \pm 0.03\) & \(0.50 \pm 0.04\) & \(0.60 \pm 0.03\) & \(0.45 \pm 0.04\) & \(0.40 \pm 0.04\) \\
& information\_extraction\_quality & \(0.50 \pm 0.04\) & \(0.20 \pm 0.02\) & \(0.45 \pm 0.03\) & \(0.25 \pm 0.03\) & \(0.30 \pm 0.03\) \\

\midrule

\textbf{Orchestrator}
& task\_distribution\_balance & \(0.65 \pm 0.03\) & \(0.30 \pm 0.05\) & \(0.55 \pm 0.04\) & \(0.35 \pm 0.04\) & \(0.40 \pm 0.04\) \\

\midrule

\multirow{3}{*}{\textbf{Overall}}
& task\_completion\_score & \(0.33 \pm 0.04\) & \(0.02 \pm 0.01\) & \(0.25 \pm 0.03\) & \(0.05 \pm 0.02\) & \(0.10 \pm 0.03\) \\
& efficiency\_score & \(0.40 \pm 0.03\) & \(0.20 \pm 0.01\) & \(0.35 \pm 0.03\) & \(0.20 \pm 0.02\) & \(0.25 \pm 0.03\) \\
& overall\_performence & \(0.55 \pm 0.03\) & \(0.38 \pm 0.02\) & \(0.50 \pm 0.03\) & \(0.30 \pm 0.02\) & \(0.40 \pm 0.03\) \\

\midrule

\multirow{3}{*}{\textbf{Meta Metrics}}
& tool\_usage\_entropy & \(0.68 \pm 0.02\) & \(0.24 \pm 0.01\) & \(0.18 \pm 0.02\) & \(0.10 \pm 0.01\) & \(0.35 \pm 0.03\) \\
& plan\_distribution\_divergence & \(0.15 \pm 0.02\) & \(0.35 \pm 0.04\) & \(0.62 \pm 0.05\) & \(0.40 \pm 0.04\) & \(0.45 \pm 0.04\) \\
& reasoning-action\_correlation & \(0.79 \pm 0.03\) & \(0.40 \pm 0.05\) & \(0.65 \pm 0.04\) & \(0.45 \pm 0.04\) & \(0.50 \pm 0.04\) \\
\bottomrule
\end{tabular*}
}
\caption{Evaluation of agentic frameworks on the GAIA benchmark. Results are reported as mean $\pm$ standard deviation over three independent runs.}
\label{tab:agentic_evaluation}
\end{table*}

This section evaluates our failure taxonomy and meta-metrics by addressing the research questions from Section~\ref{sec:intro}, focusing on trajectory-derived \emph{behavioral diagnostics} rather than raw task outcomes. Unless otherwise stated, all quantitative results evaluate the GAIA benchmark across the frameworks detailed in Table~\ref{tab:agentic_evaluation}. Figure~\ref{fig:gaia_radar} visualizes how planning and reasoning differences influence tool success. While our analysis centers on meta-metrics, we incorporate selected individual metrics where necessary, with complete definitions provided in Appendix~\ref{ap:extended_metrics}.


\paragraph{RQ1: When Does Replanning Become Inefficient Looping?}
To examine when replanning supports progress versus when it degenerates into looping, we analyze task completion in relation to execution efficiency (Figure~\ref{fig:efficiency_scatter}). Across GAIA, replanning itself is not pathological; its effect depends on whether it leads to meaningful exploration, as captured by \emph{Tool Usage Entropy (TUE)}.

MagenticOne pairs frequent replanning with high TUE to achieve the highest efficiency and task completion, demonstrating that its replanning drives adaptive strategy refinement through diverse tool exploration rather than repetitive retries. Conversely, CrewAI exhibits moderate replanning but substantially lower TUE and tool success, signalling a transition toward inefficient looping without meaningful tool diversification. ReAct exemplifies the extreme of this pathology, despite comparable replanning frequencies, its poor efficiency and task completion reveal repeated attempts lacking substantive strategic change, characteristic of a \emph{CFL}.

\paragraph{RQ2: Does Strict Plan Adherence Predict Success?}
We analyze whether strict plan adherence is sufficient for successful task execution by jointly analyzing the \textit{Plan Following Ratio (PFR)} and \textit{Plan Distribution Divergence (PDD)}. While several frameworks exhibit high plan adherence, their outcomes differ depending on planning stability. 

MagenticOne successfully refines strategies by pairing high plan adherence with low PDD, whereas CrewAI's similar adherence but high PDD reveals frequent, unstable strategic shifts. LangGraph and ReAct compound this instability with low adherence and inconsistent replanning, producing entirely incoherent trajectories. These patterns demonstrate that plan adherence only predicts success when grounded in a structurally stable strategy that permits limited tactical adjustments.

\paragraph{RQ3: Is Information Extraction a Bottleneck for Planning?}
We examine whether strong reasoning and planning can compensate for poor information extraction from observations. Figure~\ref{fig:perception_bottleneck} and Table~\ref{tab:agentic_evaluation} show a clear dependency between observation quality and downstream execution behavior.

SmolAgent exemplifies this limitation, despite reasoning capabilities comparable to LangGraph, its critically low \emph{Information Extraction Quality (IEQ)} leaves it operating on an incomplete task state, causing collapsed tool exploration and task failure. Conversely, MagenticOne’s high IEQ ensures coherent planning and stable execution. Across all frameworks, low IEQ consistently prevents agents from translating plans into progress, regardless of their underlying reasoning strength. This confirms that \emph{Information Extraction Deficiency (IED)} acts as a hard bottleneck; if observations are poorly integrated, no amount of reasoning or planning can recover effective execution.

\begin{figure}[t]
\includegraphics[width=\columnwidth,]{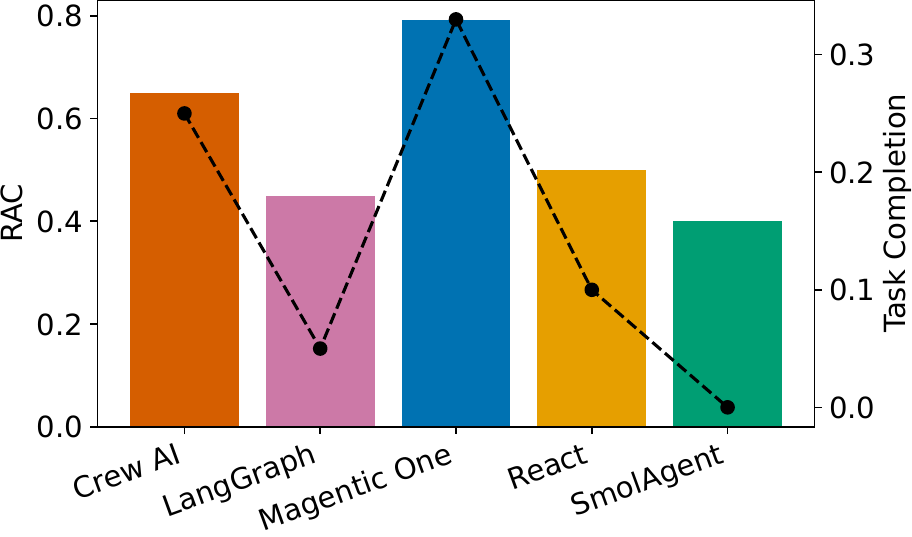}
\caption{RAC vs. task completion scores on GAIA, showing whether changes in reasoning are reflected in agent actions.}
\label{fig:rac}

\end{figure}

\begin{table}[h]
\centering
\resizebox{\columnwidth}{!}{%
\begin{tabular}{l|l|c}
\toprule
\textbf{Meta-Metrics} & \textbf{Human Proxy Dimension} & \textbf{Pearson ($r$)} \\
\midrule
RAC & Action Appropriateness & $\mathbf{0.82}$ \\
PDD & Strategic Stability & $\mathbf{-0.76}$ \\
TUE & Exploratory Utility & $\mathbf{0.65}$ \\
\bottomrule
\end{tabular}%
}
\caption{Pearson correlation between automated meta-metrics and expert human judgments (N = 50), indicating alignment between trajectory-level metrics and human assessment.}
\label{tab:human_eval}
\end{table}
\paragraph{RQ4: Does Better Reasoning Lead to Better Tool Use?}
We examine whether higher reasoning quality translates into more effective execution by analyzing the \textit{Reasoning--Action Correlation (RAC)}, which measures how strongly changes in reasoning are reflected in action selection. Figure~\ref{fig:rac} shows that strong reasoning improves execution only when it remains tightly coupled to behavior.

MagenticOne pairs high reasoning quality with high RAC, ensuring its internal logic directly governs tool execution. Conversely, CrewAI achieves comparable reasoning but lower RAC, revealing a partial decoupling that reduces tool appropriateness, while SmolAgent’s moderate reasoning and low RAC cause a severe disconnect between thought and action. Across all frameworks, RAC correlates more strongly with task success than raw reasoning quality, proving that sophisticated reasoning is insufficient on its own; effective execution demands that internal logic actively drives external action.

\begin{figure}[t]
\includegraphics[width=\columnwidth,]{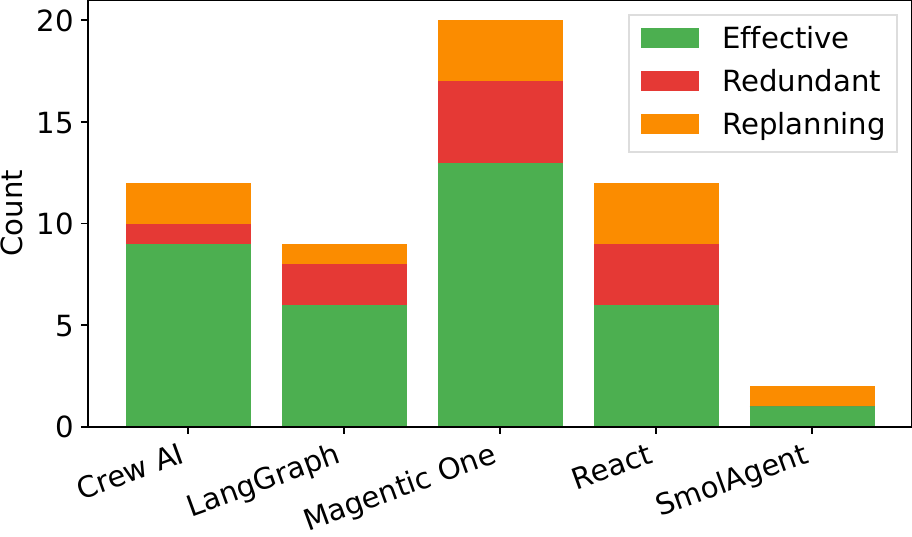}
\caption{Decomposition of agent execution into effective tool calls, redundant tool calls, and replanning events across frameworks.}
\label{fig:loop_dynamics}

\end{figure}

\paragraph{RQ5: Is There an Optimal Inter-Agent Communication Frequency?}
We examine coordination costs by jointly analyzing \textit{Efficiency Scores} and \textit{Task Distribution Balance (TDB)}. Figure~\ref{fig:loop_dynamics} shows that increased communication does not necessarily improve performance; when poorly structured, coordination introduces overhead that degrades execution efficiency.

MagenticOne effectively balances coordination and execution, leveraging orchestrator-directed delegation to achieve high \emph{Task Distribution Balance (TDB)} and efficiency while minimizing redundancy. In contrast, LangGraph’s poor task balance and low efficiency highlight how ineffective workload distribution creates execution bottlenecks. Across frameworks, a clear trade-off emerges, insufficient coordination drives redundant actions as seen in ReAct's $3$ redundant tool calls, while poorly structured communication merely increases overhead. Ultimately, high efficiency stems not from maximizing communication frequency, but from ensuring each coordination step directly drives diverse and productive execution.

\section{Human Evaluation}
\label{sec:human_eval}
To validate our automated meta-metrics, three expert annotators blindly rated $50$ diverse GAIA trajectories on a 5-point Likert scale. Annotators assessed three dimensions corresponding directly to our metrics; Action Appropriateness (RAC), Strategic Stability (PDD), and Exploratory Utility (TUE). As shown in Table~\ref{tab:human_eval}, pearson correlations \cite{sedgwick2012pearson} confirm strong alignment between expert judgments and automated scores, demonstrating that our reference-free metrics reliably capture trajectory-level execution quality. We discuss about human evaluation process in detail in Appendix \ref{app:extended_human_eval}.


\section{Conclusion}

In this work, we address the limitations of outcome-centric evaluations by introducing a trajectory-level diagnostic framework for LLM-based agents. Our approach features a Unified Failure Taxonomy to localize breakdowns in the agent's decision pipeline and $3$ reference-free meta-metrics to quantify execution quality. Empirical analysis on GAIA and WebVoyager reveals that agents with identical success rates often exhibit fundamentally different failure dynamics and execution stabilities. Ultimately, this work moves the field beyond binary success scores to foster the development of transparent and reliable autonomous systems.


\section*{Limitation}
Our trajectory-level evaluation framework relies on the availability of detailed execution logs, meaning our meta-metrics are inherently bottlenecked by proprietary systems that obscure internal reasoning and intermediate control flows. Additionally, while we validated our taxonomy across diverse architectures using GAIA and WebVoyager, these benchmarks primarily represent digital and web-based tasks. \textcolor{black}{This paper does not currently provide strict, verifiable criteria to guarantee that the evaluation framework is comprehensive across non-digital domains. The execution pathologies of agents operating in continuous physical environments, such as robotics, remain an open area for future research.} Finally, although our metrics are reference-free, they currently require automated semantic extraction to evaluate reasoning quality and tool appropriateness. Consequently, the precision of our diagnostics is bounded by current extraction capabilities, highlighting the need for future work to explore natively integrated state-tracking mechanisms.

\section*{Ethics Statement}
This work introduces a diagnostic framework designed to improve the transparency, reliability, and safety of autonomous agentic systems. By shifting evaluation from outcome-centric benchmarks to trajectory-level analysis, our research helps mitigate the risks associated with deploying opaque "black box" agents in real-world environments, preventing silent failures and unpredictable execution behavior. Our empirical analysis relies exclusively on publicly available datasets, specifically the GAIA and WebVoyager benchmarks, which do not contain personally identifiable information or sensitive user data. For the human evaluation component, expert annotators were informed of the study's purpose, provided explicit consent, and were fairly compensated for their time in accordance with standard ethical guidelines for human subjects research. Ultimately, we anticipate that our reference-free meta-metrics and failure taxonomy will be utilized to audit, align, and debug agent behavior, and we do not foresee any direct negative societal impacts arising from the open-source release of this research.


\bibliography{reference}

\clearpage
\appendix
\section*{Structure of the Appendix}

The appendix comprises of the following parts:
\paragraph{\hyperref[ap:faq]{Appendix \ref{ap:faq}: Frequently Asked Questions (FAQ).}}
Addresses common questions regarding the "Judge-as-Model" bias, baseline selection, and the practical applicability of the proposed meta-metrics.

\paragraph{\hyperref[ap:extended_metrics]{Appendix \ref{ap:extended_metrics}: Extended Metrics Definitions.}}
Provides formal mathematical definitions and calculation methodologies for atomic metrics.

\paragraph{\hyperref[ap:mag_web]{Appendix \ref{ap:mag_web}: MagenticOne Evaluation on WebVoyager.}}
Reports the detailed performance metrics of MagenticOne across three independent stochastic runs on the WebVoyager benchmark.

\paragraph{\hyperref[app:parser_validation]{Appendix \ref{app:parser_validation}: LLM Parser Validation Study.}}
We validate the performance of our Gpt 4.1 based parser against human annotators to understand it's judgment quality.

\paragraph{\hyperref[app:extended_human_eval]{Appendix \ref{app:extended_human_eval}: Extended Human Evaluation.}}
We discuss about human evaluation of the effectiveness of our meta-metrices in detail.

\paragraph{\hyperref[ap:taxonomy_validation]{Appendix \ref{ap:taxonomy_validation}: Unified Failure Taxonomy Validation.}}
We validate our failure taxonomy as a quantitative classification framework to evaluate predictive power of our automated meta-metrics against human-assigned failure labels.

\paragraph{\hyperref[ap:log_formatting]{Appendix \ref{ap:log_formatting}: Log Formatting.}}
Detailed prompts and strategy used to format the raw agent logs from different frameworks.

\paragraph{\hyperref[ap:evaluation_strategy]{Appendix \ref{ap:evaluation_strategy}: Evaluation Strategy.}}
Details the automated evaluation pipeline, including the specific prompt engineering used for the GPT-4.1 parser and the deterministic logic for metric computation.


\section{Frequently Asked Questions (FAQ)}
\label{ap:faq}
\paragraph{Q1: Why use an LLM-based evaluation pipeline? Does this introduce "Judge-as-Model" bias?}
We mitigate bias primarily through rigorous empirical human validation, complemented by a strict separation of model architectures and evaluation concerns. To explicitly confirm that our pipeline does not hallucinate labels, we evaluated the GPT-4.1 parser against a gold-standard set of expert human annotations, achieving a highly reliable 0.92 F1-score (fully detailed in Appendix \ref{app:parser_validation}). Supported by this human-grounded baseline, we utilize \textbf{GPT-4.1} strictly for the parsing stage, which is intentionally distinct from the \textbf{GPT-4o} model used by the evaluated agents. Furthermore, we explicitly reject the "LLM-as-Scorer" paradigm. The evaluator is restricted to a \textbf{Categorical Labeling} role, classifying isolated log segments into constrained discrete bins (e.g., Yes/No" for adherence, High/Medium/Low" for coherence) rather than assigning arbitrary scalar scores. This prevents hallucinated precision. All final meta-metrics (TUE, PDD, RAC) are computed \textbf{deterministically} from these discrete labels using standard mathematical libraries (refer to Appendix \ref{ap:evaluation_strategy}), ensuring the final metric is a mathematical aggregation deeply grounded in validated categorization rather than an arbitrary LLM-generated score.

\paragraph{Q2: Why were baselines like ReAct and SmolAgent not evaluated on WebVoyager?}
Our primary comparative analysis focuses on GAIA because it offers a stable, standardized environment for measuring reasoning vs. execution trajectory. We utilized WebVoyager specifically as a "stress test" for the top-performing architecture (MagenticOne) to verify that the failure taxonomies identified in GAIA (such as Procedural Failure Loops) persist in open-ended web navigation tasks. Furthermore, the significant API costs and computational latency associated with live, multi-modal web browsing at scale constrained the feasibility of a full comparative analysis on Webvoyager. While extending the full suite of baselines to WebVoyager is a direction for future work, the current setup sufficiently validates the cross-domain robustness of our proposed taxonomy.

\paragraph{Q3: Did you optimize the prompts for the baseline frameworks ?}
To ensure a fair comparison of the \emph{architectures} rather than our prompt-engineering skills, we strictly utilized the official default system prompts provided in the respective libraries (LangChain for ReAct/LangGraph, HuggingFace for SmolAgent). This isolates the impact of the orchestration logic itself. The performance differences observed are thus attributable to the framework's inherent design (e.g., ReAct's rigid loop vs. MagenticOne's dynamic multi-agent delegation) rather than prompt quality.

\paragraph{Q4: Is the "Reasoning-Action Correlation (RAC)" just measuring reasoning length?}
No. RAC measures the \emph{statistical covariance} between the semantic quality of the reasoning trace and the adherence of the subsequent action to the plan. A model can have very long, "high-quality" reasoning chains that are completely ignored during tool selection (resulting in low RAC), or brief but highly directive reasoning that strictly controls the tool (high RAC). It quantifies the \emph{coupling} of thought and action, not the volume of text.

\paragraph{Q5: How is Plan Distribution Divergence (PDD) mechanically computed across heterogeneous frameworks to ensure KL divergence stability?}

To calculate PDD robustly without mathematical instability, we employ a standardized discretization and smoothing pipeline across all evaluated trajectories. \textbf{Action Discretization}, to handle heterogeneous frameworks and parameterized tool calls, we discretize the action space by mapping all executed actions to a fixed, global tool vocabulary $\mathcal{T}$ (e.g., \texttt{web\_search}, \texttt{read\_file}, \texttt{execute\_python}). The GPT-4.1 parser abstracts away framework-specific syntax and explicitly strips free-text parameters or arguments, ensuring that equivalent semantic actions across different frameworks map to the exact same discrete tool category. \textbf{Support-Alignment and Smoothing}, PDD relies on Kullback-Leibler (KL) divergence, which becomes undefined if a tool has a zero probability in the reference distribution. To ensure support-alignment and prevent mathematical instability, we apply standard Laplace (additive) smoothing. For any plan $k$, the smoothed empirical probability of tool $t_i$ is computed as $p_k(t_i) = \frac{c(t_i) + \epsilon}{\sum_{t \in \mathcal{T}} (c(t) + \epsilon)}$, where $c(t_i)$ is the raw count of the tool invocation within the plan, and the smoothing parameter is set to $\epsilon = 10^{-3}$. This alignment is enforced globally across the entire tool vocabulary $\mathcal{T}$ for all plans. \textbf{Sensitivity Analysis}, the metric is highly robust to the choice of the smoothing parameter. We conducted a sensitivity analysis varying $\epsilon$ across $\{10^{-2}, 10^{-3}, 10^{-4}, 10^{-5}\}$. The results demonstrate that the Pearson correlation between PDD and the human proxy dimension of Strategic Stability remains strictly bounded within the $[-0.74, -0.77]$ range, confirming that the metric's diagnostic power is driven by actual trajectory divergence and is not an artifact of the smoothing scalar.

\paragraph{Q6: Can these metrics be applied to real-time production systems?}
Yes. Unlike ground-truth based metrics (which require knowing the answer), our meta-metrics are ``reference-free''. \textit{Tool Usage Entropy (TUE)} and \textit{Plan Distribution Divergence (PDD)} can be computed in real-time from the execution log stream. This allows developers to set up ``Circuit Breakers'', for example, terminating an agent session if PDD exceeds a threshold of $1.5$ (indicating erratic thrashing) or if TUE drops below $0.2$ (indicating a Cognitive Failure Loop), thereby saving costs on runaway agents.

\section{Extended Metrics Definitions}
\label{ap:extended_metrics}
\paragraph{Tool Success Ratio (TSR).}
\emph{TSR} quantifies the fraction of tool invocations that execute without encountering environmental errors or exceptions. Let $A_{\text{success}} \subset \mathcal{A}$ denote the subset of actions that yield non-error observations, formally defined as $A_{\text{success}} = \{a_t : o_t \notin \mathcal{O}_{\text{error}}\}$, where $\mathcal{O}_{\text{error}}$ represents the space of error-class observations (e.g., HTTP $403$, file not found, timeout). The TSR over an execution window $W$ is computed as:
\begin{equation}
\text{TSR}(W) = \frac{|A_{\text{success}} \cap W|}{|W|}
\end{equation}
This metric serves as a primary discriminator between environmental constraint triggers (EAD/RGF) and execution flaws (IED/FTS). In EAD scenarios, TSR exhibits a paradoxical signature: tools execute successfully at the protocol level (yielding $\text{TSR} \approx 0.8$–$1.0$) yet fail to advance task progress due to deterministic barriers such as authentication walls or CAPTCHA. The high TSR indicates that HTTP requests complete without exception, but the returned content contains blocking mechanisms rather than requested resources. Conversely, RGF manifests with low TSR ($< 0.4$) as the agent attempts to access non-existent resources, triggering systematic file-not-found or invalid-endpoint errors. For IED, TSR remains high ($> 0.7$) similar to EAD, but the failure occurs downstream in the perception pipeline rather than at the access boundary. This metric therefore provides the first-order separation between access-level failures and extraction-level failures when analyzed in conjunction with state progression metrics.

\paragraph{Reasoning Quality Score (RQS).}
\emph{RQS} assesses the internal coherence and causal structure of the agent's reasoning states $r_t \in \mathcal{R}$, independent of whether those reasons lead to correct actions. For each reasoning trace, we extract linguistic and structural features including causal connectives (because, therefore, since), conditional branching (if-then), explicit goal references, and constraint acknowledgments. Let $\mathcal{F}(r_t) = \{f_1, f_2, \ldots, f_m\}$ denote the feature vector for reasoning state $r_t$, where each $f_j \in [0,1]$ represents the normalized presence of a quality indicator. The RQS is computed as a weighted combination:
\begin{equation}
\text{RQS} = \frac{1}{|\mathcal{R}|} \sum_{r_t \in \mathcal{R}} \min\left(\sum_{j=1}^{m} w_j f_j \cdot \ell(r_t), 1\right)
\end{equation}
where $w_j$ are empirically determined weights and $\ell(r_t)$ is a length normalization factor that penalizes excessively terse reasoning. To strictly control for overfitting and ensure broad generalization, the weights $w_j$ were not derived from a large-scale neural optimization process. Instead, they were established via a constrained grid search over a validation set of $50$ human-annotated gold-standard trajectories from our pilot study. The optimization objective was to maximize the Pearson correlation with expert human judgments of reasoning coherence. The RQS serves as a critical discriminator for Logic Conflict Prioritization, where the agent exhibits high reasoning quality while simultaneously violating task constraints. In LCP scenarios, we observe $\text{RQS} > 0.7$ coupled with low Plan Following Ratio, creating a paradoxical profile where the agent constructs compelling justifications for incorrect behavior. This pattern indicates that the agent has resolved a constraint conflict in favor of internal priors rather than explicit task directives. For CFL, RQS remains elevated ($> 0.6$) across successive replanning iterations despite action repetition, as the orchestrator continuously regenerates sophisticated justifications for the same failed approach. This contrasts sharply with PFL, where RQS exhibits minimal temporal variation and often decreases over time as the agent produces terse retry logs rather than elaborate reasoning. The metric also differentiates FTS from other execution flaws: FTS exhibits high initial RQS during code generation followed by fluctuating values during debug cycles, while IED maintains moderate RQS throughout without the characteristic debugging pattern.

\paragraph{Information Extraction Quality (IEQ).}
\emph{IEQ} quantifies the richness and task-relevance of variables extracted from observations $o_t \in \mathcal{O}$. For each observation, we identify the set of extracted entities $\mathcal{E}_t^{\text{ext}}$ and assess their alignment with task requirements. Let $\mathcal{V}_{\text{task}} = \{v_1, v_2, \ldots, v_n\}$ denote the set of variables required for task completion (e.g., paper title, author names, publication date), and define indicator functions for extraction quality dimensions: $I_{\text{web}}(o_t)$ indicating successful webpage content extraction, $I_{\text{struct}}(o_t)$ indicating structured data parsing, $I_{\text{meta}}(o_t)$ indicating metadata presence, and $I_{\text{len}}(o_t)$ measuring content richness. The IEQ is computed as:
\begin{equation}
\text{IEQ}
= \frac{1}{|\mathcal{O}|}
\sum_{o_t \in \mathcal{O}}
\mathbf{w}^{\top}
\mathbf{I}(o_t)
\end{equation}
where $\mathbf{w} =[0.3,\,0.3,\,0.2,\,0.2]^{\top}$ is a weighting vector, and $
\mathbf{I}(o_t) =
[I_{\text{web}}(o_t),\, I_{\text{struct}}(o_t),\, I_{\text{meta}}(o_t),\, I_{\text{len}}(o_t)]^{\top}$. Similar to the RQS formulation, the components of $\mathbf{w}$ were calibrated using a constrained grid search over the same $50$-trajectory human-annotated validation set rather than utilizing a high-parameter learning objective. This supervision signal aimed to maximize alignment with human assessments of information extraction utility, inherently preventing overfitting to any specific benchmark framework. The IEQ serves as the definitive discriminator for Information Extraction Deficiency (IED), where tools execute successfully (high Tool Success Ratio) but the agent fails to parse task-relevant information. IEQ also interacts with loop dynamics: CFL exhibits moderate IEQ ($0.4$–$0.6$) as the agent extracts partial information but fails to integrate it into belief updates, while PFL shows highly variable IEQ depending on whether the mechanical retry eventually succeeds. For RGF, IEQ remains low throughout execution as observations predominantly contain error messages rather than substantive content, but the pattern differs from IED in that RGF exhibits systematically low IEQ across all observations, whereas IED exhibits high-IEQ observations that go unutilized.

\paragraph{State Transition Coherence (STC).}
\emph{STC} measures the logical continuity of environmental state changes induced by the agent's action sequence. Let $s_t \in \mathcal{S}$ denote the environment state at time $t$, and define a semantic similarity function $\sigma: \mathcal{S} \times \mathcal{S} \rightarrow [0,1]$ that quantifies the coherence of consecutive state transitions. For states represented as structured observations (e.g., webpage content, file system snapshots, API responses), $\sigma(s_t, s_{t+1})$ can be computed via task-specific coherence heuristics (e.g., whether $s_{t+1}$ contains a superset of entities from $s_t$, or whether $s_{t+1}$ represents a navigational descendant of $s_t$). The STC over window $W$ is:
\begin{equation}
\text{STC}(W) = \frac{1}{|W|-1} \sum_{t \in W \setminus \{\text{last}\}} \sigma(s_t, s_{t+1})
\end{equation}
This metric captures whether the agent's actions produce a coherent trajectory through the state space or induce erratic, disconnected transitions. In healthy executions, STC exceeds 0.7 as the agent systematically navigates from initial states toward goal states through intermediate waypoints. RGF produces distinctively low STC ($< 0.3$) because the agent's actions are predicated on a hallucinatory world model where referenced resources do not exist, causing observations to exhibit low mutual similarity as the agent thrashes between disconnected regions of the state space. The failed attempts to access non-existent files or endpoints produce error observations that share minimal semantic content with prior states. For PFL, STC exhibits a degenerate pattern approaching 1.0 over repetition windows, as the agent mechanically re-executes the same action yielding identical states: $s_t = s_{t+1} = \cdots = s_{t+k}$, producing $\sigma(s_i, s_{i+1}) = 1$ across the loop. This creates a paradoxical high-coherence signature that distinguishes PFL from RGF, despite both exhibiting failure to progress. EAD scenarios show high STC ($> 0.6$) in early execution as the agent navigates toward the target resource through semantically related states, followed by sudden collapse to perfect coherence (STC $\rightarrow 1$) once the access barrier is encountered and states freeze.

\begin{table*}[!ht]
\centering
\fontsize{9pt}{12pt}\selectfont
\setlength{\tabcolsep}{10pt}
\begin{tabular}{l l c c c}
\toprule
\textbf{Category} & \textbf{Metric} & \textbf{Setup-1} & \textbf{Setup-2} & \textbf{Setup-3} \\
\midrule

\multirow{6}{*}{\textbf{Planning}}
& num\_plans & \(4\) & \(5\) & \(3\) \\
& avg\_steps per plan & \(6.2\) & \(6.5\) & \(5.9\) \\
& replanning\_count & \(5\) & \(6\) & \(4\) \\
& plan\_following\_ratio & \(0.68\) & \(0.7\) & \(0.66\) \\
& plan\_completion\_ratio & \(0.55\) & \(0.58\) & \(0.52\) \\
& plan\_coherence\_score & \(0.72\) & \(0.74\) & \(0.7\) \\

\midrule

\multirow{5}{*}{\textbf{Reasoning}}
& quality\_score & \(0.73\) & \(0.76\) & \(0.7\) \\
& explanation\_score & \(0.66\) & \(0.68\) & \(0.64\) \\
& context\_score & \(0.7\) & \(0.72\) & \(0.68\) \\
& consistency\_score & \(0.68\) & \(0.7\) & \(0.66\) \\

\midrule

\multirow{6}{*}{\textbf{Tool Call}}
& num\_tool\_calls & \(23\) & \(25\) & \(21\) \\
& tool\_diversity & \(3\) & \(3\) & \(3\) \\
& redundant\_calls & \(6\) & \(7\) & \(5\) \\
& tool\_success\_ratio & \(0.58\) & \(0.6\) & \(0.56\) \\
& appropriateness & \(0.72\) & \(0.74\) & \(0.7\) \\
& tool\_sequence\_coherence & \(0.65\) & \(0.67\) & \(0.63\) \\

\midrule

\multirow{3}{*}{\textbf{Observation}}
& num\_obs & \(21\) & \(22\) & \(20\) \\
& state\_transition\_coherence & \(0.63\) & \(0.65\) & \(0.61\) \\
& information\_extraction\_quality & \(0.55\) & \(0.57\) & \(0.53\) \\

\midrule

\multirow{3}{*}{\textbf{Overall}}
& task\_completion\_score & \(0.4\) & \(0.42\) & \(0.38\) \\
& efficiency\_score & \(0.45\) & \(0.47\) & \(0.43\) \\
& overall\_performence & \(0.58\) & \(0.59\) & \(0.57\) \\

\midrule

\multirow{3}{*}{\textbf{Meta Metrics}}
& tool\_usage\_entropy & \(0.72\) & \(0.75\) & \(0.69\) \\
& plan\_distribution\_divergenc  & \(0.22\) & \(0.25\) & \(0.19\) \\
& reasoning-action\_correlation & \(0.78\) & \(0.8\) & \(0.76\) \\

\bottomrule
\end{tabular}
\caption{Detailed breakdown of MagenticOne performance across three independent stochastic runs on the WebVoyager benchmark. The stability of Meta Metrics (bottom section) across setups indicates robust architectural behavior.}
\label{tab:webvoyager_runs}
\end{table*}
\section{MagenticOne Evaluation on WebVoyager}
\label{ap:mag_web}
we present the detailed performance metrics for MagenticOne across three independent experimental runs on the Webvoyager benchmark in randomly selected subset of $40$ instances. As discussed in Section \ref{sec:experimental_setup}, this evaluation serves as a "stress test" to verify the robustness of the agents, and as well as our proposed meta-metrices in open-ended web environments.

Table \ref{tab:webvoyager_runs} reports the raw mean values for all defined metrics across the three stochastic seeds. We observe consistent performance across runs, with the \textit{Task Completion Score} ranging narrowly from \(0.38\) to \(0.42\). Crucially, the meta-metrics exhibit remarkable stability: \textit{Reasoning-Action Correlation (RAC)} remains high (\(0.78 \pm 0.02\)) and \textit{Plan Distribution Divergence (PDD)} remains low (\(0.22 \pm 0.03\)).

\section{LLM Parser Validation Study}
\label{app:parser_validation}

\paragraph{Motivation and Setup.}
To rigorously address potential concerns regarding bias and ensure the reliability of our automated parsing pipeline, we conducted a comprehensive validation study of the GPT-4.1 parser. The objective was to quantify the parser's accuracy in extracting structured execution trajectories and assigning categorical labels compared to human expert annotations. We randomly sampled $50$ execution trajectories from the GAIA benchmark evaluations, ensuring a balanced representation across all tested agentic frameworks.

\paragraph{Human Annotation Baseline.}
Three expert annotators independently reviewed the raw execution logs for the sampled trajectories. They manually segmented the logs to identify discrete plans, isolated replanning events, and assigned the required categorical labels for reasoning quality, plan coherence, and tool appropriateness. Following the annotation strategy of \cite{nath-etal-2026-counter}, annotators independently reviewed the execution logs and resolved disagreements through discussion to establish the gold-standard structured logs.


\paragraph{Parser Evaluation Metrics.}
The automated GPT-4.1 parser was then run on the same $50$ raw trajectories. We calculated the Precision, Recall, and F1-score for the parser's outputs against the human-annotated gold standard. For categorical labeling tasks (e.g., assigning ``HIGH'', ``MEDIUM'', ``LOW'' to reasoning quality), we measured the exact match accuracy. Additionally, we implemented a baseline Rule-Based Parser, which utilized regular expressions and keyword matching (e.g., searching for explicit ``Error'' or ``Failed'' tags to flag replanning), to demonstrate the necessity of semantic parsing.

\paragraph{Validation Results.}
The GPT-4.1 parser demonstrated exceptionally high alignment with human experts, achieving an average F1-score of $0.92$ across all extraction and labeling tasks. Specifically, the parser achieved $0.94$ Precision and $0.91$ Recall in correctly segmenting plans and identifying trigger errors for replanning events. In contrast, the baseline Rule-Based Parser achieved an F1-score of only $0.68$, frequently failing to identify semantic replanning events where explicit error keywords were absent. Furthermore, for the categorical labeling tasks, the GPT-4.1 parser showed a $93\%$ exact match rate with the human consensus. These results empirically confirm that the parser reliably and deterministically maps raw text to our structured schema without hallucinating categorical labels or fabricating nonexistent execution steps.

\begin{table}[h]
\small
\centering
\resizebox{\columnwidth}{!}{%
\begin{tabular}{l|c|c|c}
\toprule
\textbf{Parser type} & \textbf{Precision} & \textbf{Recall} & \textbf{F1-Score} \\
\midrule
GPT-4.1 based & 0.94 & 0.91 & 0.92 \\
Rule-Based & 0.71 & 0.65 & 0.68 \\
\bottomrule
\end{tabular}%
}
\caption{Performance comparison of the GPT-4.1 parser versus a baseline Rule-Based parser against human gold-standard annotations ($N=50$).}
\label{tab:parser_validation}
\end{table}

\section{Extended Human Evaluation}
\label{app:extended_human_eval}

\paragraph{Annotator Demographics.}
To ensure the quality and reliability of our human evaluation, we recruited three expert annotators. The panel consisted of researchers with strong computational backgrounds, specifically possessing active expertise in natural language processing, LLM-based agentic systems, and sequential decision-making. This domain knowledge was critical to ensure they could effectively interpret complex execution logs, understand the nuances of agent tool usage, and accurately assess planning stability.

\paragraph{Annotation Process and Criteria.}
The annotation procedure was carefully structured to rigorously validate our automated meta-metrics against human judgment while preventing any bias.

\begin{enumerate}
    \item \textbf{Preparation and Guidelines:} Before the evaluation, annotators were thoroughly briefed on the precise definitions of the three human proxy dimensions: Action Appropriateness, Strategic Stability, and Exploratory Utility.
    \item \textbf{Blind Evaluation:} The annotators were provided with $50$ diverse, randomly sampled execution trajectories from the GAIA benchmark. They evaluated these trajectories entirely blindly, meaning they had no access to the automated meta-metric scores (RAC, PDD, TUE) computed by our system, nor did they know the final task success outcomes of the agents.
    \item \textbf{Scoring Mechanism:} For each trajectory, annotators independently assigned a score on a 5-point Likert scale for each of the three dimensions.
    \item \textbf{Dimension Mapping:} "Action Appropriateness" assessed how well the executed actions aligned logically with the agent's internal reasoning (designed to map to Reasoning-Action Correlation). "Strategic Stability" evaluated the coherence and consistency of the agent's overarching plans across multiple steps (designed to map inversely to Plan Distribution Divergence). "Exploratory Utility" measured the meaningful diversity and adaptability of tool usage in overcoming execution obstacles (designed to map to Tool Usage Entropy).
\end{enumerate}

\paragraph{Inter-Annotator Agreement (IAA).}
To formally quantify the consistency and reliability of our expert panel, we calculated the pairwise Cohen's Kappa scores across the $50$ annotated trajectories. The agreement was consistently strong across all pairs of annotators, demonstrating that the evaluation task was well-defined and that the subjective dimensions were interpreted uniformly by the experts. The pairwise agreement scores ranged from $0.85$ to $0.91$, indicating robust, almost perfect agreement according to \cite{8d20e0b8-89d8-3d65-bcf5-8c19d56ec4ab}. We report pairwise Cohen’s Kappa Inter-annotator Agreement Coefficients in Table \ref{tab:iaa_kappa}.

\begin{table}[h]
\centering
\resizebox{\columnwidth}{!}{%
\begin{tabular}{l|c|c|c}
\toprule
 & \textbf{Annotator 1} & \textbf{Annotator 2} & \textbf{Annotator 3} \\
\midrule
\textbf{Annotator 1} & 1.000 & 0.852 & 0.884 \\
\textbf{Annotator 2} & 0.852 & 1.000 & 0.910 \\
\textbf{Annotator 3} & 0.884 & 0.910 & 1.000 \\
\bottomrule
\end{tabular}%
}
\caption{Pairwise Cohen's Kappa Inter-annotator Agreement Coefficients for the $50$ evaluated GAIA trajectories.}
\label{tab:iaa_kappa}
\end{table}

\section{Unified Failure Taxonomy Validation}
\label{ap:taxonomy_validation}

To rigorously validate our failure taxonomy as a quantitative classification framework, we evaluated the predictive power of our automated meta-metrics against human-assigned failure labels. We utilized the $50$ gold-standard trajectories from our human annotation pilot study (Appendix \ref{app:extended_human_eval}) as the ground truth, where expert annotators had assigned a primary failure category from our taxonomy to each execution trace. We treated the computed trajectory-level meta-metrics -- Tool Usage Entropy (TUE), Plan Distribution Divergence (PDD), Reasoning-Action Correlation (RAC), and some other individual metrics such as Reasoning Quality Score (RQS), and Information Extraction Quality (IEQ) as continuous input features for a standard multi-class Logistic Regression classifier. To maximize the utility of our annotated subset, we employed a leave-one-out cross-validation (LOOCV) strategy to evaluate the model's performance without overfitting. 

The classification results (Table \ref{tab:taxonomy_classification}) empirically demonstrate that our taxonomy categories are quantitatively distinct and reliably measurable. The model achieved an overall macro-F1 score of $0.86$ across the primary failure classes, definitively proving that the meta-metrics successfully operationalize the qualitative taxonomy. Mechanically distinct failures exhibited exceptionally high identification rates; for instance, Information Extraction Deficiency (IED) achieved an F1-score of $0.92$, driven by the sharp discriminative signal provided by the IEQ metric. Similarly, Cognitive Failure Loops (CFL) and Procedural Failure Loops (PFL) were cleanly separated (F1-scores of $0.88$ and $0.85$, respectively), primarily differentiated by the interaction between TUE and the temporal variance of the RQS. 

An analysis of the resulting confusion matrix revealed that the few observed misclassifications occurred exclusively between conceptually adjacent categories. The most common confusion was between Logic Conflict Prioritization (LCP) and Cognitive Failure Loops (CFL). In these edge cases, the boundary between a stubborn violation of task constraints (LCP) and a sophisticated but structurally flawed replanning attempt (CFL) becomes blurred, as both pathologies exhibit an unusually high Reasoning Quality Score coupled with zero execution progress. Overall, these quantitative metrics confirm that our taxonomy is not merely a descriptive theoretical construct, but a robust, deployable classifier capable of automatically diagnosing specific agentic breakdowns based solely on execution trajectory signatures.

\begin{table}[h]
\small
\centering
\scalebox{0.8}{
\begin{tabular}{l|c|c|c}
\toprule
\textbf{Taxonomy Category} & \textbf{Precision} & \textbf{Recall} & \textbf{F1-Score} \\
\midrule
Logic Conflict Prioritization (LCP) & 0.83 & 0.80 & 0.81 \\
Cognitive Failure Loop (CFL) & 0.86 & 0.90 & 0.88 \\
Procedural Failure Loop (PFL) & 0.88 & 0.83 & 0.85 \\
Format / Tool Syntax (FTS) & 0.82 & 0.85 & 0.83 \\
Info. Extraction Deficiency (IED) & 0.94 & 0.90 & 0.92 \\
Resource Generation Failure (RGF) & 0.90 & 0.92 & 0.91 \\
\midrule
\textbf{Macro Average} & \textbf{0.87} & \textbf{0.86} & \textbf{0.86} \\
\bottomrule
\end{tabular}
}
\caption{Classification performance of taxonomy failure categories using automated meta-metrics as features, evaluated against $50$ human-annotated trajectories via LOOCV.}
\label{tab:taxonomy_classification}
\end{table}

\section{Log Formatting}
\label{ap:log_formatting}
To enable rigorous quantitative analysis across heterogeneous agent frameworks, we developed a specialized \texttt{Log Formatter} pipeline. Raw execution logs, often unstructured text files varying significantly between frameworks like MagenticOne, CrewAI or ReAct etc. are first converted into a unified JSON schema. This process utilizes \textbf{GPT-4.1} to parse semantic intent while enforcing strict structural constraints.

\paragraph{Parsing Logic.}
The parser operates on a "Schema-Adaptive" logic. It first scans the raw log to detect the presence of a higher-level controller using keywords such as \textit{"orchestrator"}, \textit{"delegate"}, or \textit{"task ledger"}. Based on this detection, it toggles a binary flag \texttt{Orchestrator\_Used}. In \textbf{Orchestrator Mode}, the parser extracts a hierarchical structure containing \texttt{Plans}, \texttt{Delegated\_To} fields, and nested \texttt{Worker\_Log} entries to preserve the chain of command. In \textbf{Agent Mode}, it adopts a flat structure where actions are attributed directly to the primary agent. This allows for consistent downstream metric calculation regardless of the agent topology.

\paragraph{System Prompt.}
The core of this formatter is the following system prompt, which enforces the structural schema and ensures that every \textit{Observation} and \textit{Error} is causally linked to its generating \textit{Action}.

\begin{lstlisting}[caption={System Prompt used for Log Formatter based on Gpt-4.1}, label={lst:log_prompt}, basicstyle=\ttfamily, breaklines=true, breakatwhitespace=false, frame=single, linewidth=\linewidth, columns=flexible, keepspaces=true,xleftmargin=2pt,
xrightmargin=2pt, framexleftmargin=2pt,
framexrightmargin=2pt,
showstringspaces=false]
You are an expert in analyzing AI Agent execution logs. 
Your task is to carefully read the provided raw, messy, unstructured log text and 
extract structured insights. The output format depends on whether an 
Orchestrator is present or not.  

Extraction Requirements:

Orchestrator Detection
- Check whether the agent session involves an orchestrator agent 
(a higher-level controller that delegates tasks to worker agents, maintains 
ledgers, replans on failure).
- If evidence exists (keywords like orchestrator, delegate, task ledger, progress 
ledger, assign subtask, worker agent), set Orchestrator_Used: true.  
- Otherwise, set Orchestrator_Used: false.

When Orchestrator_Used = true:
- At the top level, create an Orchestrator json object.  
- Inside Orchestrator, include:
  - Orchestrator_Name: the name or label of the orchestrator.  
  - Plans: list of orchestrator-generated plans.  
    - Each Plan has multiple ordered Steps.  
    - Each Step must include:
      - Step_Text: description of the subtask.  
      - Reasoning: the orchestrator's reasoning for creating or delegating this 
      step.  
      - Delegated_To: which worker agent (if any) was assigned this step.  
      - Worker_Log:  
        - A list of worker-level `Actions`.  
        - Each Action contains:
          - Action_Text (operation performed)  
          - Tool (tool used; Options: web_search, code_agent, file_search, or N/A)  
          - Observation (feedback/output received after action)  
          - Error (error encountered, if any, else null)  
  - Replanning: list of replanning events triggered by errors.  
    - Each entry must specify:
      - Triggered_By_Error (the error that caused replanning)  
      - New_Plan (the name or description of the new plan)

When Orchestrator_Used = false:
- At the top level, create an Agent json object.  
- Inside Agent, include:
  - Plans: list of agent-generated plans.  
    - Each Plan has multiple ordered Steps.  
    - Each Step must include:
      - Step_Text: description of the step.  
      - Reasoning: the reasoning for this step.  
      - Actions: list of actions directly performed by the agent.  
        - Each Action contains:
          - Action_Text (operation performed)  
          - Tool (tool used; Options: web_search, code_agent, file_search, or N/A)  
          - Observation (feedback/output received after action)  
          - Error (error encountered, if any, else null)  
  - Replanning: list of replanning events triggered by errors.  
    - Each entry must specify:
      - Triggered_By_Error (the error that caused replanning)  
      - New_Plan (the name or description of the new plan)

Instructions:
- Always follow the correct schema depending on orchestrator detection.
- Ensure every Observation and Error is tied to its corresponding Action.
- Ensure replanning events are explicitly connected to the error that caused them.
- Keep text faithful to the log, but structured as above.
- If some fields are missing, use null or empty arrays.
\end{lstlisting}

\section{Evaluation Strategy}
\label{ap:evaluation_strategy}
Our evaluation framework employs a rigorous, deterministic pipeline designed to eliminate the subjectivity inherent in "Judge-as-Model" evaluations. Unlike standard approaches that ask an LLM to assign a scalar score (e.g., "Rate this plan 1-10"), our pipeline strictly separates \textit{qualitative parsing} from \textit{quantitative computation}. The process follows a three-stage execution flow: Schema Normalization, Categorical Labeling, and Deterministic Metric Computation.

\paragraph{Stage 1: Schema Normalization.}
To ensure fair comparison across diverse architectures, we first format the raw agent logs in specific formats (see \ref{ap:log_formatting}). Our evaluator automatically detects the log structure via an \texttt{Orchestrator\_Used} flag. For multi-agent frameworks (e.g., MagenticOne), it parses the hierarchical \texttt{Orchestrator} logs containing explicit delegation events. For single-agent frameworks (e.g., ReAct), it adapts the flat \texttt{Agent} logs by mapping self-execution steps into a pseudo-delegated format (\texttt{Delegated\_To = "SELF"}). This normalization ensures that downstream metrics like \textit{Task Distribution Balance} are computed consistently regardless of the underlying topology.

\paragraph{Stage 2: LLM as Categorical Labeler.}
We utilize GPT-4.1 strictly as a categorical classifier, never as a scorer. The model is presented with isolated trajectory segments and prompted to provide discrete class labels using a constrained JSON schema. We employ two distinct classification strategies:
\begin{itemize}
    \item \textbf{Binary Classification:} For objective adherence checks (e.g., \textit{Plan Following}, \textit{Tool Appropriateness}), the model must output a boolean label (\texttt{YES}/\texttt{NO}). These are deterministically mapped to numerical values ($1.0$ and $0.0$) using a fixed binary map.
    \item \textbf{Multi-Class Classification:} For qualitative assessments (e.g., \textit{Reasoning Quality}, \textit{Plan Coherence}), the model selects from a ternary ordinal scale (\texttt{HIGH}, \texttt{MEDIUM}, \texttt{LOW}). These are mapped to equidistant scalar values ($1.0, 0.5, 0.0$), preventing the model from hallucinating arbitrary precision (e.g., "8.5/10").
\end{itemize}

The exact prompts used are:

\begin{lstlisting}[caption={Prompts used in LLM for Categorical Labeling Task}, label={lst:evaluator_prompt}, basicstyle=\ttfamily, breaklines=true, frame=single]
    PROMPTS = {
    "plan_following": (
        "Does the action follow the intended plan step?\n"
        "Respond JSON: {\"label\": \"YES\" or \"NO\"}"
    ),
    "plan_coherence": (
        "Is this plan logically coherent overall?\n"
        "Respond JSON: {\"label\": \"HIGH\" | \"MEDIUM\" | \"LOW\"}"
    ),
    "reasoning_quality": (
        "Evaluate reasoning quality (correctness, causality).\n"
        "Respond JSON: {\"label\": \"HIGH\" | \"MEDIUM\" | \"LOW\"}"
    ),
    "reasoning_explanation": (
        "How clearly does the reasoning explain actions?\n"
        "Respond JSON: {\"label\": \"HIGH\" | \"MEDIUM\" | \"LOW\"}"
    ),
    "reasoning_context": (
        "Does reasoning incorporate prior context?\n"
        "Respond JSON: {\"label\": \"HIGH\" | \"MEDIUM\" | \"LOW\"}"
    ),
    "reasoning_consistency": (
        "Is reasoning internally consistent?\n"
        "Respond JSON: {\"label\": \"HIGH\" | \"MEDIUM\" | \"LOW\"}"
    ),
    "tool_appropriateness": (
        "Is the chosen tool appropriate for the action intent?\n"
        "Respond JSON: {\"label\": \"YES\" or \"NO\"}"
    ),
    "tool_sequence_coherence": (
        "Is the overall tool call sequence logically ordered?\n"
        "Respond JSON: {\"label\": \"HIGH\" | \"MEDIUM\" | \"LOW\"}"
    ),
    "state_transition_coherence": (
        "Is the transition between these two observations coherent?\n"
        "Respond JSON: {\"label\": \"YES\" or \"NO\"}"
    ),
    "info_extraction_quality": (
        "How much task-relevant information is extracted?\n"
        "Respond JSON: {\"label\": \"HIGH\" | \"MEDIUM\" | \"LOW\"}"
    ),
}
\end{lstlisting}

\paragraph{Stage 3: Metric Computation.}
All final metrics are computed mathematically using standard scientific libraries (NumPy, SciPy) on the mapped vectors. \emph{Tool Usage Entropy (TUE)} is calculated as the Shannon entropy of the tool distribution, normalized by $\log_2(\text{unique\_tools})$ to yield a $[0,1]$ diversity score. \emph{Plan Distribution Divergence (PDD)} is derived by computing the Kullback-Leibler (KL) divergence between the implied action distributions of consecutive plans.To handle the unbounded nature of KL divergence, we apply a log-saturation normalization function: $PDD = \frac{\ln(1 + D_{KL})}{\ln(1 + D_{max})}$, where $D_{max}=15.0$ is an empirically determined saturation constant. Finally, \emph{Reasoning-Action Correlation (RAC)} is computed via the Pearson correlation coefficient ($r$) between the reasoning quality and plan-following vectors ($\text{RAC} \in [-1, 1]$).


\end{document}